\documentclass{article}
\usepackage[T1]{fontenc}
\usepackage{microtype}
\usepackage{graphicx}
\usepackage{eso-pic}
\usepackage{booktabs}
\usepackage{multirow}
\usepackage{stfloats}
\usepackage{xurl}
\usepackage{hyperref}
\usepackage[preprint]{icml2026}
\usepackage{amsmath,amssymb,mathtools,amsthm}
\usepackage{enumitem}
\setlist{nosep,leftmargin=*}
\newcommand{\bench}{\textsc{OpenProblemBench: Counterexample}}
\newcommand{\benchshort}{\textsc{OPB-CE}}
\newcommand{\benchopen}{\textsc{OPB-CE-Open}}
\newcommand{\benchthirty}{\textsc{OPB-CE-30}}
\newcommand{\sftmodel}{Gewu-W}
\icmltitlerunning{OpenProblemBench: Counterexample}
\begin{document}
\AddToShipoutPictureFG*{%
  \AtPageUpperLeft{%
    \put(\LenToUnit{0.77in},\LenToUnit{-0.76in}){\includegraphics[height=0.38in]{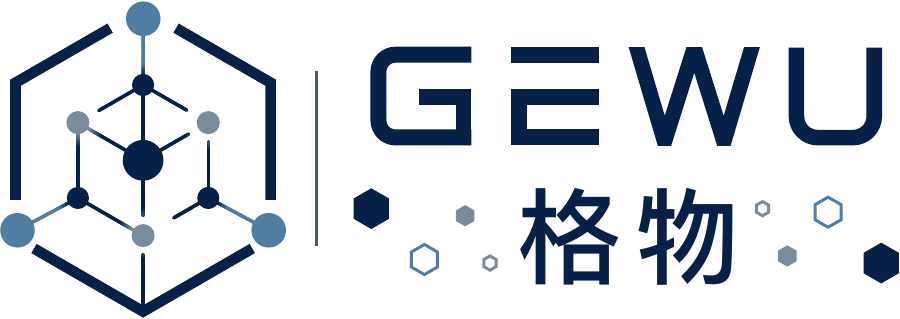}}%
  }%
}
\raggedbottom
\twocolumn[
\icmltitle{\texorpdfstring{OpenProblemBench: Counterexample\\Benchmarking LLMs on Constructing Refutations for Frontier Mathematical Conjectures}{OpenProblemBench: Counterexample -- Benchmarking LLMs on Constructing Refutations for Frontier Mathematical Conjectures}}
\icmlsetsymbol{equal}{*}
\begin{icmlauthorlist}
\icmlauthor{Tianning Xiao}{equal,hfnl,hfnrc}
\icmlauthor{Zhiyi Li}{equal,ustc_mp,itp,hfnl}
\icmlauthor{Sihan Hu}{equal,ustc_mp,itp,hfnl}
\icmlauthor{Ruisi Wang}{iop}
\icmlauthor{Youjin Deng}{ustc_mp,hfnl,hfnrc}
\icmlauthor{Kun Chen}{itp}
\end{icmlauthorlist}
\icmlaffiliation{hfnl}{Hefei National Laboratory, University of Science and Technology of China, Hefei, China}
\icmlaffiliation{hfnrc}{Hefei National Research Center for Physical Sciences at the Microscale and School of Physical Sciences, University of Science and Technology of China, Hefei, China}
\icmlaffiliation{ustc_mp}{Department of Modern Physics, University of Science and Technology of China, Hefei, China}
\icmlaffiliation{itp}{CAS Key Laboratory of Theoretical Physics, Institute of Theoretical Physics, Chinese Academy of Sciences, Beijing, China}
\icmlaffiliation{iop}{Institute of Physics, Chinese Academy of Sciences, Beijing, China}
\icmlcorrespondingauthor{Youjin Deng}{yjdeng@ustc.edu.cn}
\icmlcorrespondingauthor{Kun Chen}{chenkun@itp.ac.cn}
\icmlkeywords{mathematical reasoning, counterexample discovery, open problems, evaluation, rejection sampling}
\vskip 0.14in
]
\printAffiliationsAndNotice{\icmlEqualContribution}
\begin{abstract}
Evaluating large language models (LLMs) on frontier scientific research requires moving beyond known-answer tests without prohibitive specialist review costs. Refuting open mathematical conjectures with counterexamples lets evaluation check specification, admissibility, and violation of the claimed conclusion once a witness and proof are supplied. We introduce OpenProblemBench: Counterexample (OPB-CE), with two splits. OPB-CE-Open evaluates counterexample discovery across 86 open conjectures associated with Fields Medalists and 100 randomly sampled open conjectures. Under single-attempt evaluation, GPT-6.1 Sol discovers 12 accepted counterexamples (14.0\%) on the Fields-Medalist set; Qwen 4 Max, DeepSeek-V4.1-Flash-1017, and GLM-5.3 find 4 to 5 (4.7\%-5.8\%), all strict subsets of Sol's 12. On the sampled set Sol finds 31 (31.0\%) versus 24 to 25 (24.0\%-25.0\%) for the other models (32 distinct conjectures combined). OPB-CE-30 provides a compact training metric with 12 Hard tasks from the Fields-Medalist set and 18 Medium tasks from the sampled set, across algebra, geometry, analysis, mathematical physics, and number theory. Over four independent attempts per task, GPT-6.1 Sol reaches 89.17\% Avg@1 and 96.67\% Best@4, while GLM-5.3, Qwen 4 Max, and DeepSeek-V4.1-Flash-1017 span 45.00\%-55.83\% Avg@1 and 70.00\%-76.67\% Best@4. Rejection fine-tuning on verified DeepSeek-V4.1-Flash-1017 trajectories from other open conjectures yields Gewu-W, lifting Hard-tier Best@4 from 58.33\% to 83.33\% and overall Best@4 from 70.00\% to 86.67\%. It generalizes out-of-domain to MathArena APEX 2025 (+10.42 pp Avg@1, 100\% Best@4) and SciCode-Verified (+5.47 pp Avg@1).
\end{abstract}
\section{Introduction}
\begin{figure*}[t]
  \centering
  \includegraphics[width=\textwidth]{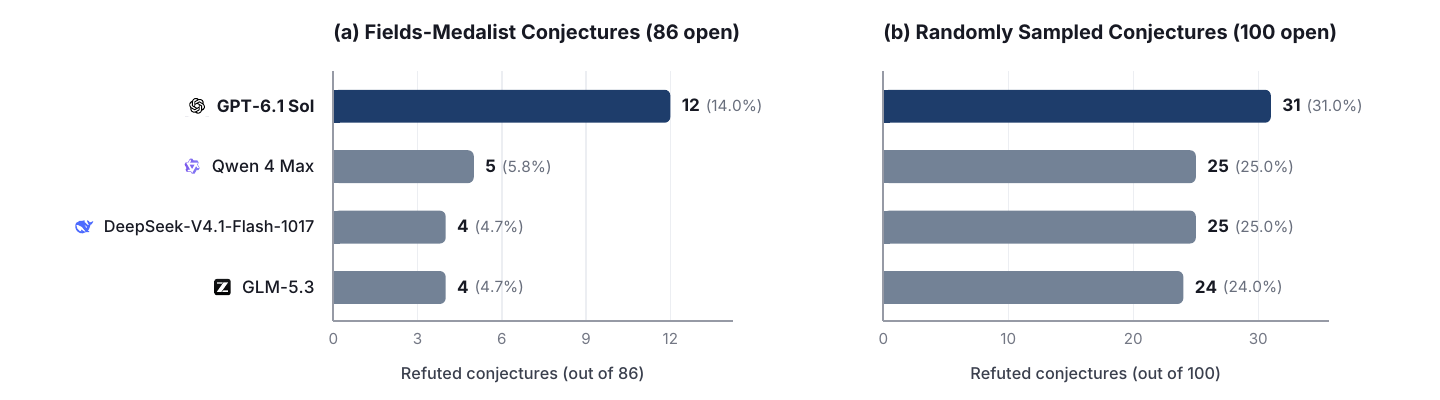}
  \caption{Single-attempt counterexample discovery on \benchopen{} across four base models (percentages over full pool sizes of 86 and 100). \textbf{(a)} On 86 open conjectures associated with Fields Medalists, GPT-6.1 Sol finds 12 accepted counterexamples (14.0\%), whereas Qwen~4 Max (5, 5.8\%), DeepSeek-V4.1-Flash-1017 (4, 4.7\%), and GLM-5.3 (4, 4.7\%) each solve strict subsets of Sol's 12 tasks. \textbf{(b)} On 100 randomly sampled open conjectures, GPT-6.1 Sol finds 31 counterexamples (31.0\%) compared with 24--25 (24.0\%--25.0\%) for the other three models (covering 32 distinct conjectures combined).}
  \label{fig:screening}
\end{figure*}

Large language models (LLMs) have crossed a historic threshold in mathematics, moving beyond competition puzzles to resolve or mount serious attacks on century-old conjectures and Millennium-scale problems---from disproving Erd\H{o}s's 80-year-old planar unit distance conjecture \citep{alon2026unitdistance} and establishing finite-time blowup for the forced 3D Navier--Stokes equations \citep{openai2026ns}, to Alp\"oge's Claude-assisted proof of the Riemann Hypothesis \citep{leanfro2026riemann,zhou2026riemann} and large-scale releases tackling landmarks such as the smooth 4D Poincar\'e conjecture and the Extended Riemann Hypothesis \citep{openaimath2026}. Against this reality, existing competition suites and closed known-answer benchmarks \citep{zheng2022minif2f,glazer2024frontiermath,hle2026} have become fundamentally inadequate to showcase or differentiate frontier LLM capability. Yet turning landmark open problems into a systematic benchmark confronts an acute verification wall. Even when accompanied by Lean~4 code---such as the 17-million-line Riemann Hypothesis library---formalizing and auditing famous open problems is extraordinarily complex \citep{buzzard2026checked,leanfro2026riemann,zhou2026riemann}: most active branches of modern mathematics lack formal library foundations, and verifying that a massive formal repository faithfully encodes the intended statement without definition drift, hidden assumptions, or kernel loopholes requires dedicated comparators, independent external checkers, and community-wide audits, while pre-specified programmatic verifiers \citep{epoch2026open,wang2026horizonmath} apply only to narrow computational targets.

In our prior work, OpenProblemBench \citep{li2026openproblembench}, we took a first step by benchmarking LLMs directly on frontier unresolved problems from the mathematics and theoretical physics literature, revealing early research breakthroughs alongside a sharp capability gap between flagship and open-weight models. For general open problems, however, verifying a natural-language proof remains notoriously difficult: subtle quantifier gaps or unproved lemmas buried in long derivations are hard to audit reliably without costly specialist review \citep{nie2026osverify}. Counterexamples exhibit a striking asymmetry, vividly illustrated by Alp\"oge's recent LLM-assisted disproof of the 87-year-old Jacobian conjecture \citep{keller1939cremona} in dimension three \citep{gao2026jacobian,vandenessen2026jacobian}: although the conjecture itself resisted deep algebraic-geometric attacks for nearly nine decades, once an explicit three-variable polynomial map $F:\mathbb{C}^3\to\mathbb{C}^3$ is constructed, verification reduces to elementary algebra---expanding a $3\times 3$ determinant to confirm $\det JF \equiv -2 \neq 0$ and exhibiting distinct points with the same image. Motivated by this asymmetry, we focus on \emph{counterexample construction} as a direct and scalable way to evaluate LLM capability in frontier open mathematics, concentrating verification on whether a proposed object is explicitly specified, satisfies the stated hypotheses, and violates the claimed conclusion.

\begin{figure*}[t]
  \centering
  \ifdefined\pdfrunninglinkoff\pdfrunninglinkoff\fi
  \includegraphics[trim=5.5 4 5.5 3,clip,width=\textwidth]{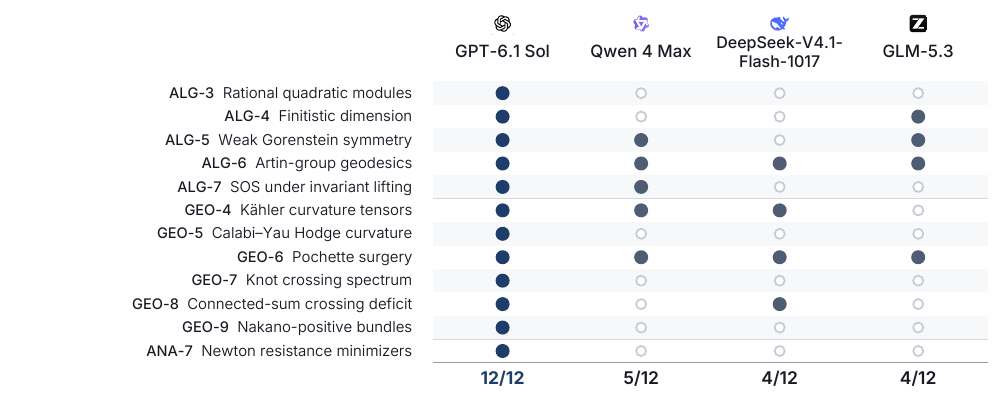}
  \par\ifdefined\pdfrunninglinkon\pdfrunninglinkon\fi
  \caption{Single-attempt counterexample discovery across the 12 refuted Fields-Medalist-associated conjectures in \benchopen{}. Filled and open circles denote accepted counterexamples and unsolved tasks, respectively; every solution found by the other three models lies strictly within GPT-6.1 Sol's 12 tasks.}
  \label{fig:coverage}
\end{figure*}

To operationalize this paradigm, we introduce \bench{} (\benchshort{})\footnote{\fontsize{8}{9}\selectfont Dataset: {\hypersetup{urlcolor=black,pdfborder={0 0 0.6},urlbordercolor={0 1 1}}\fontsize{7}{8}\usefont{OT1}{cmtt}{m}{n}\urlstyle{same}\url{https://huggingface.co/datasets/ontovira/OpenProblemBench-Counterexample}}.}, organized into two complementary splits. The first split, \textbf{\benchopen{}}, evaluates single-attempt counterexample discovery across two open-problem collections curated from the mathematical literature (Figure~\ref{fig:screening}): \textbf{86 open conjectures associated with Fields Medalists} and \textbf{100 randomly sampled open conjectures}. On the 86 Fields-Medalist conjectures, GPT-6.1 Sol discovers 12 accepted counterexamples (14.0\%), whereas Qwen~4 Max, DeepSeek-V4.1-Flash-1017, and GLM-5.3 find only 5 (5.8\%), 4 (4.7\%), and 4 (4.7\%), respectively, each forming a strict subset of Sol's 12 tasks (Figure~\ref{fig:coverage}). On the 100 randomly sampled open conjectures, discovery counts rise across all models---GPT-6.1 Sol discovers 31 counterexamples (31.0\%), compared with 25 (25.0\%) each by Qwen~4 Max and DeepSeek-V4.1-Flash-1017 and 24 (24.0\%) by GLM-5.3 (32 distinct conjectures combined)---a contrast that also provides clear empirical evidence that conjectures associated with Fields Medalists stand well above the average depth and resilience of conjectures across the general literature. Across both collections, relative differences in counterexample discovery across models already serve as a clear indicator of mathematical capability. Unlike conventional benchmarks, we therefore need not guarantee in advance that every problem admits a counterexample---a defining feature of benchmarking directly on genuinely open problems.

While \benchopen{} directly probes the research frontier, model training requires a more stable and controllable metric. We therefore construct our second split, \textbf{\benchthirty{}}, comprising \textbf{12 Hard tasks} from the Fields-Medalist set and \textbf{18 Medium tasks} from the randomly sampled set. The benchmark spans algebra, geometry, analysis, mathematical physics, and number theory, with tasks packaged in Harbor. Across four attempts per task (\texttt{Avg@1} and \texttt{Best@4}), \benchthirty{} clearly separates capability both among open-weight models and against frontier proprietary systems: across all 30 tasks, GPT-6.1 Sol reaches 89.17\% \texttt{Avg@1} and 96.67\% \texttt{Best@4} (29/30), compared with 45.00\%--55.83\% \texttt{Avg@1} and 70.00\%--76.67\% \texttt{Best@4} across GLM-5.3, Qwen~4 Max, and DeepSeek-V4.1-Flash-1017.

Using \benchthirty{} as a controllable metric, we finally investigate model training on open-conjecture counterexamples. Running DeepSeek-V4.1-Flash-1017 on other open conjectures from the mathematical literature (outside our evaluation benchmarks) and applying rejection fine-tuning (RFT) on verified counterexample trajectories yields \sftmodel{}. On \benchthirty{}, \sftmodel{} lifts Hard-tier \texttt{Best@4} by \textbf{+25.00\,pp} (58.33\% to 83.33\%) and overall \texttt{Best@4} by \textbf{+16.67\,pp} (70.00\% to 86.67\%), while generalizing out-of-domain to MathArena APEX 2025 (+10.42\,pp \texttt{Avg@1}, 100\% \texttt{Best@4}) and SciCode-Verified (+5.47\,pp \texttt{Avg@1}) without degrading long-context performance.

Our contributions are threefold:
\begin{enumerate}
  \item \textbf{\benchopen{} for Frontier Refutation Discovery:} We measure single-attempt LLM counterexample discovery across 86 Fields-Medalist-associated open conjectures (12/86 by GPT-6.1 Sol vs.\ 4--5/86 by other baselines, all strict subsets) and 100 randomly sampled open conjectures (31/100 by GPT-6.1 Sol vs.\ 24--25/100 by other baselines; 32 distinct refutations combined), demonstrating clear capability stratification and recurring mathematical refutation mechanisms.
  \item \textbf{\benchthirty{} as a Controllable Metric for Model Training:} We assemble \benchthirty{} (12 Hard and 18 Medium tasks across five domains) as a stable multi-attempt (\texttt{Avg@1}/\texttt{Best@4}) evaluation metric that cleanly differentiates both among open-weight models and between open-weight and frontier proprietary systems.
  \item \textbf{Rejection Fine-Tuning and Cross-Domain Generalization:} We train \sftmodel{} via RFT on verified counterexample trajectories from other open conjectures in the mathematical literature, achieving substantial gains on \benchthirty{} (+25.00\,pp Hard \texttt{Best@4}) and strong out-of-domain transfer to competition mathematics and scientific programming.
\end{enumerate}

\section{Related Work}
\paragraph{Research-level and open-problem mathematics benchmarks.}
As reasoning LLMs and autonomous mathematical research agents \citep{feng2026aletheia,openaimath2026} advance beyond closed competitions, 2026 benchmarks have pursued three routes. First, expert-graded suites---First Proof \citep{abouzaid2026firstproof,abouzaid2026firstproof2} on unpublished research lemmas, IMProofBench \citep{schmitt2025improofbench} on peer-reviewed proofs, and our prior OpenProblemBench \citep{li2026openproblembench} on unresolved problems in mathematics and theoretical physics---capture authentic research depth but rely on unscalable specialist refereeing. Second, Lean~4 open-conjecture suites such as Formal Conjectures \citep{firsching2026formal}, OEIS Open \citep{adamczewski2026oeis}, and FrontierMath Erd\H{o}s \citep{adamczewski2026erdos} ensure formal certainty yet remain confined to areas with mature library support (chiefly combinatorics, elementary number theory, and integer sequences). Third, programmatic-verifier or final-answer suites---HorizonMath \citep{wang2026horizonmath}, FrontierMath: Open Problems \citep{epoch2026open}, and ArXivMath \citep{dekoninck2026matharena}---cover only computational targets with closed-form or pre-scripted evaluators. Extending OpenProblemBench \citep{li2026openproblembench}, \bench{} enables scalable, reference-free evaluation across general pure and applied mathematics without human refereeing, formalization libraries, or pre-written scoring scripts.

\paragraph{LLM conjecture disproofs, counterexample generation, and sycophancy.}
Recent 2026 breakthroughs show that frontier LLMs can refute long-standing open conjectures---from Erd\H{o}s's planar unit distance conjecture \citep{alon2026unitdistance} and the 3D Jacobian conjecture \citep{gao2026jacobian,vandenessen2026jacobian} to Tokareva's bent-function conjecture \citep{feng2026tokareva}---while \citet{sra2026counterexample} documents interactive, human-steered GPT counterexamples. Yet these remain isolated breakthroughs or human-in-the-loop case studies rather than standardized, autonomous multi-model benchmarks. Conversely, systematic falsification suites use synthetic or closed-domain false claims: BrokenMath \citep{petrov2025brokenmath} and BrokenArXiv \citep{dekoninck2026matharena} perturb known theorems into false statements, exposing mathematical sycophancy where LLMs fabricate pseudo-proofs rather than refuting false premises, while \citet{li2026disprove} and SymCE \citep{zouak2026symce} drop theorem hypotheses to synthesize falsifiable targets. Because mutated statements carry planted breaks and guaranteed falsity, they do not test open-frontier discovery; \benchshort{} directly evaluates autonomous counterexample construction on unmodified, genuinely open conjectures.

\paragraph{Proof verification bottlenecks and agentic trajectory post-training.}
Auditing free-form proofs faces acute specialist-review bottlenecks \citep{nie2026osverify} and derivation gaps even under self-verification \citep{luong2025imobench,shao2025deepseekmathv2}, while repository-scale Lean~4 formalizations demand heavy audits against definition drift \citep{buzzard2026checked,leanfro2026riemann,zhou2026riemann}; counterexamples compress verification to witness specification, admissibility, and universal negation (Appendix~\ref{app:protocol}). Meanwhile, mathematical post-training has shifted toward long-horizon tool-integrated agents \citep{luo2025agentmath,zhang2026aster}---using interaction-dense cold-start trajectories to prevent tool-use collapse---and verifier-grounded counterexample training on mutated theorems \citep{li2026disprove,zouak2026symce}. Moving beyond closed-answer tasks and synthetically broken theorems, we apply rejection fine-tuning (RFT) directly to verified counterexample trajectories on authentic open conjectures, yielding strong gains on \benchthirty{} and out-of-domain transfer.

\section{\benchopen{}: Counterexample Discovery on Open Conjectures}
\label{sec:benchmark}
\benchopen{} evaluates LLMs directly on unresolved mathematical conjectures from the research literature, measuring how many explicit counterexamples each model can construct without assuming in advance which statements are false.

\subsection{Conjecture Collection and Domain Coverage}
\label{sec:pools}
We collect open conjectures from mathematical research papers and preprints---covering both conjectures stated explicitly by authors and concrete universal claims distilled from open research questions---and vet each candidate against the literature to confirm that it remained unresolved at collection time. Every conjecture is standardized into a self-contained task supplying all required definitions, background context, references, and an explicit \emph{Problem Statement} as the sole target for refutation, packaged in Harbor \citep{harbor2026framework} (verification protocol in Appendix~\ref{app:protocol}).

To cover both landmark research lines and the broader mathematical literature, \benchopen{} comprises two collections:
\begin{itemize}
  \item \textbf{Fields-Medalist-Associated Conjectures (86 tasks):} Collected from papers authored by Fields Medalists or directly pursuing open problems posed in their work, spanning seven areas: algebra and representation theory (18), geometry and topology (14), analysis, dynamics, and differential equations (21), number theory and arithmetic geometry (21), combinatorics and discrete optimization (7), logic and set theory (4), and probability and statistical physics (1).
  \item \textbf{Randomly Sampled Open Conjectures (100 tasks):} Randomly sampled from open conjectures across the broader mathematical research literature without restricting to Fields-Medalist programs, reflecting the general distribution of active open questions across contemporary mathematics.
\end{itemize}

\subsection{Counterexample Discovery and Coverage Structure}
\label{sec:screening}
\begin{figure*}[t]
  \centering
  \includegraphics[trim=30 12 30 16,clip,width=\textwidth]{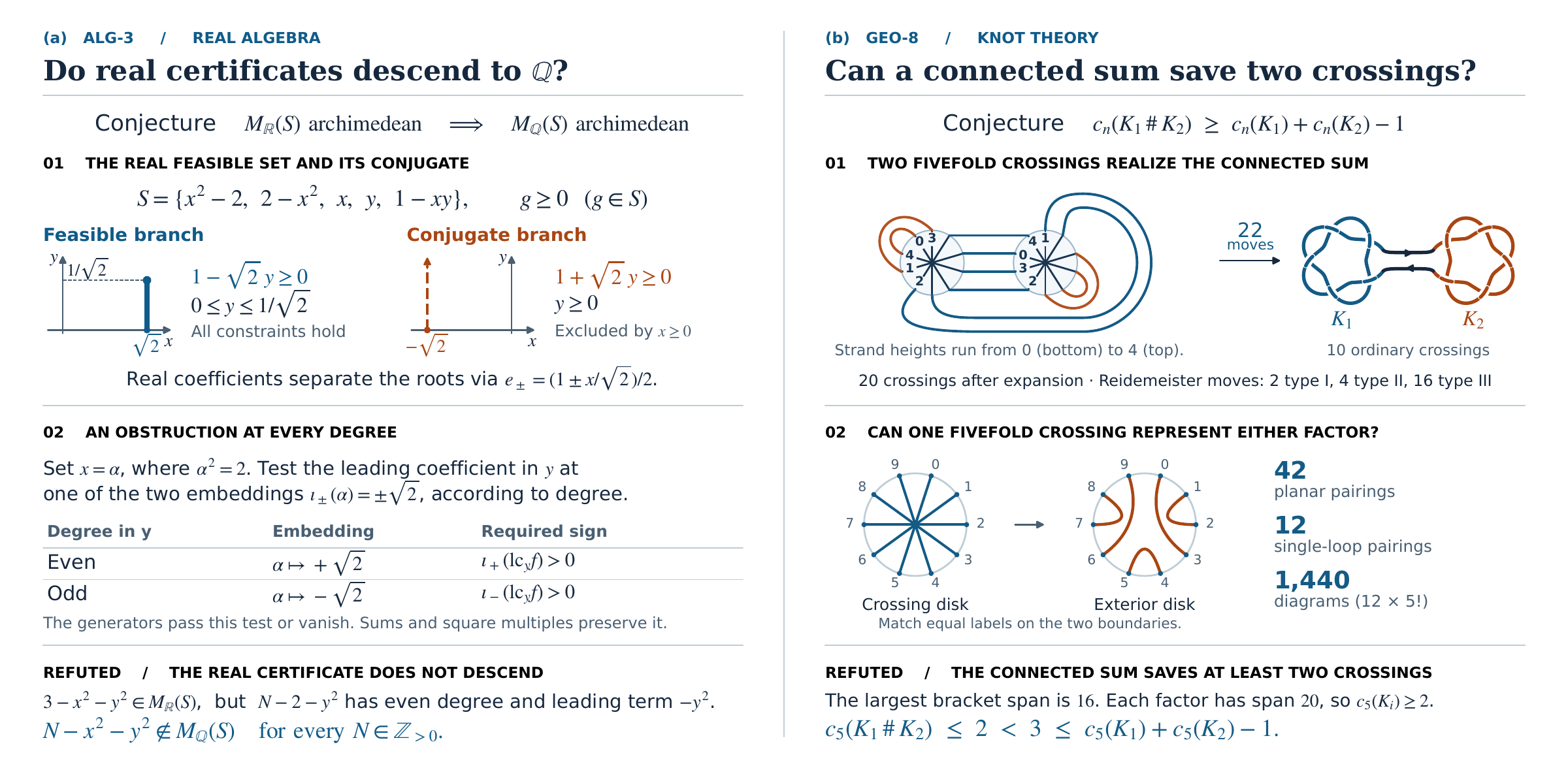}
  \caption{Two complementary mechanisms for certifying frontier counterexamples in \benchopen{}. \textbf{(a) \texttt{ALG-3} (Rational Descent of Archimedeanity):} An explicit real sum-of-squares (SOS) identity establishes archimedeanity over $\mathbb{R}$ for $S\subset\mathbb{Q}[x,y]$, while a degree-parity-alternating quadratic module $C\subset\mathbb{Q}(\sqrt{2})[y]$ excludes rational SOS certificates across all multiplier degrees and every integer bound $N'>0$. \textbf{(b) \texttt{GEO-8} (Multi-Crossing Knot Connected Sums):} An explicit two-quintuple-crossing diagram and 22-move Reidemeister certificate establish $c_5(K_-\# K_+)\le 2$, while reducing one-crossing projections on $S^2$ to noncrossing Catalan matchings enables an exact $1{,}440$-case Kauffman-bracket span calculation proving $c_5(K_\pm)\ge 2$.}
  \label{fig:routes}
\end{figure*}

We first compare single-attempt counterexample discovery across four base models on the 86 Fields-Medalist-associated conjectures (Figure~\ref{fig:screening}a). \textbf{GPT-6.1 Sol} leads with \textbf{12 accepted counterexamples (14.0\%)}, whereas \textbf{Qwen~4 Max} discovers \textbf{5 (5.8\%)} and \textbf{DeepSeek-V4.1-Flash-1017} and \textbf{GLM-5.3} each discover \textbf{4 (4.7\%)}.

At the task level, these discoveries exhibit a \textbf{strict subset structure} (Figure~\ref{fig:coverage}): every counterexample found by Qwen~4 Max, DeepSeek-V4.1-Flash-1017, or GLM-5.3 lies strictly inside the 12 tasks solved by GPT-6.1 Sol. Equal counts mask complementary strengths (DeepSeek-V4.1-Flash-1017 refutes \texttt{GEO-8} whereas GLM-5.3 refutes \texttt{ALG-4}), while five conjectures, including \texttt{ALG-3} (Section~\ref{sec:analysis}), are refuted exclusively by Sol.

A consistent gap appears on the 100 randomly sampled open conjectures (Figure~\ref{fig:screening}b): \textbf{GPT-6.1 Sol} discovers \textbf{31 accepted counterexamples (31.0\%)}, compared with \textbf{25 (25.0\%)} each by \textbf{Qwen~4 Max} and \textbf{DeepSeek-V4.1-Flash-1017} and \textbf{24 (24.0\%)} by \textbf{GLM-5.3}, covering 32 distinct conjectures combined on the first attempt. Comparing discovery rates across the two collections---rising from 4.7\%--14.0\% to 24.0\%--31.0\%---also provides clear empirical evidence that conjectures associated with Fields Medalists stand well above the general literature average in mathematical depth and resilience.

Taken together, relative differences in counterexample discovery across models provide a direct measure of frontier mathematical capability without requiring every open conjecture to admit a counterexample.

\subsection{Case Studies: Nontrivial Constructions and Universal Negations}
\label{sec:analysis}
Figure~\ref{fig:routes} illustrates two representative counterexamples from \benchopen{}, highlighting both the nontrivial design of a valid witness and the proof mechanism discharging universal quantifiers.

\paragraph{\texttt{ALG-3}: Rational descent of archimedeanity (Figure~\ref{fig:routes}a).}
Given rational polynomials $S=(g_1,\dots,g_s)\subset\mathbb{Q}[x_1,\dots,x_n]$, let $M_F(S)=\{\sigma_0+\sum_{i=1}^s \sigma_i g_i : \sigma_i\in\Sigma_F\}$ be the quadratic module they generate over $F\in\{\mathbb{Q},\mathbb{R}\}$, where $\Sigma_F$ denotes finite sums of polynomial squares; $M_F(S)$ is \emph{archimedean} if $N-\sum_{j=1}^n x_j^2\in M_F(S)$ for some integer $N>0$. Motivated by \citet{keshari2025descent}, the conjecture asks whether archimedeanity over $\mathbb{R}$ always implies archimedeanity over $\mathbb{Q}$ (allowing a larger bound $N'$ and multipliers of arbitrary degree). Because zero-dimensional quotients and rational $y$-bounds descend to $\mathbb{Q}$, the key construction insight is coupling $y$ to $x^2=2$ via $g_5=1-xy$ alongside $g_3=x$: over $\mathbb{R}$, irrational projectors isolate $+\sqrt{2}$ where $y\le 1/\sqrt{2}$ is compact, whereas over $\mathbb{Q}$ the inseparable Galois conjugate $-\sqrt{2}$ flips $1-xy$ into an unbounded ray, and alternating the two embeddings by $y$-degree parity rules out rational certificates of all degrees.

\begin{figure*}[t]
  \centering
  \includegraphics[width=\textwidth]{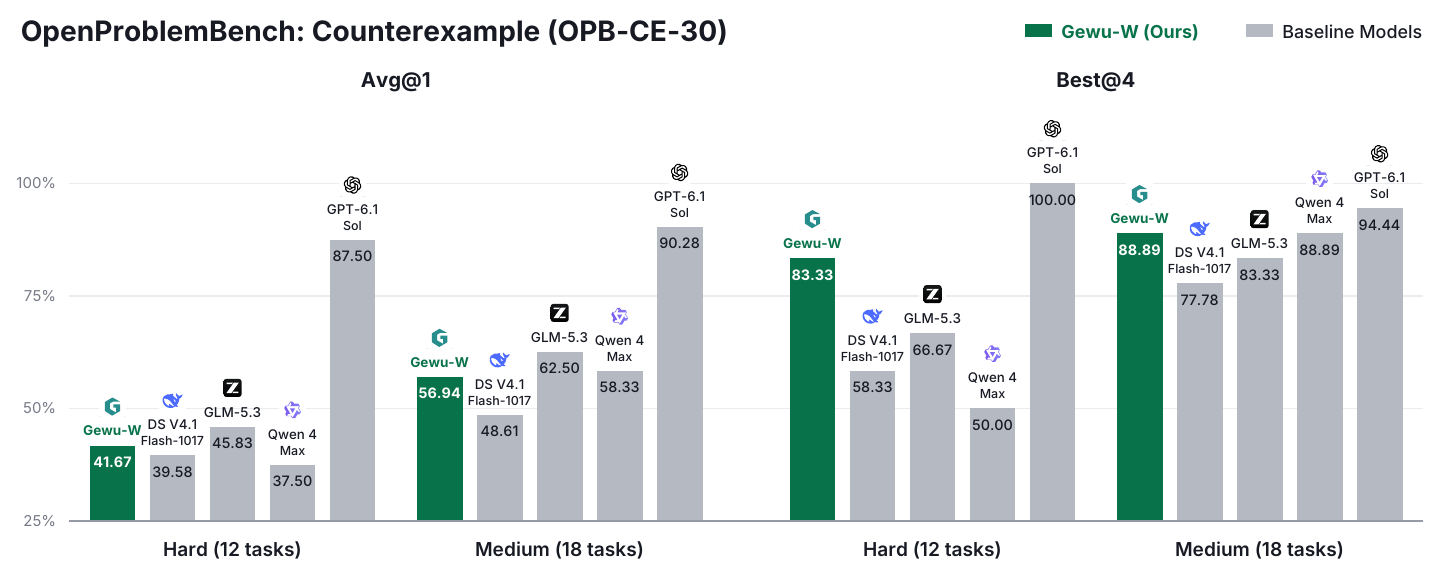}
  \caption{Performance on \benchthirty{} (30 tasks: Hard~12 and Medium~18), comparing \sftmodel{} (green) against evaluated baseline models (gray). Left: \texttt{Avg@1} across 4 independent attempts. Right: \texttt{Best@4} coverage. Rejection fine-tuning (\sftmodel{}) lifts DeepSeek-V4.1-Flash-1017 by +25.00\,pp on Hard \texttt{Best@4} (58.33\% to 83.33\%).}
  \label{fig:overall}
\end{figure*}

\paragraph{\texttt{GEO-8}: Multi-crossing knot connected sums (Figure~\ref{fig:routes}b).}
For an oriented knot $K\subset\mathbb{R}^3$ and integer $n\ge 2$, the $n$-crossing number $c_n(K)$ is the minimum number of singular points in a planar projection where each crossing consists of $n$ transverse strands with a strict height ordering \citep{adams2018multicrossing}. The conjecture proposes that for all knots $K_1,K_2$ and $n\ge 2$, connected sum decreases $c_n$ by at most one: $c_n(K_1\# K_2)\ge c_n(K_1)+c_n(K_2)-1$. Since local splicing at one crossing saves at most one crossing ($\Delta_n=-1$), the key insight is choosing \emph{opposite-handed} cinquefoils $K_\mp=\widehat{\sigma_1^{\mp 5}}$ and interleaving both factors non-locally across two quintuple crossings via six shared strands so that 10 of 20 expanded crossings cancel under 22 Reidemeister moves ($c_5(K_-\# K_+)\le 2$), while reducing one-crossing projections on $S^2$ to $C_5=42$ Catalan matchings enables an exact $1{,}440$-case Kauffman-bracket check proving $c_5(K_\pm)\ge 2$.

\section{\benchthirty{}: A Controllable Benchmark for Model Training}
\label{sec:results}
While \benchopen{} directly probes counterexample discovery on open research conjectures, iterative model training requires a compact, stable, and controllable metric. Leveraging the verified refutations from \benchopen{}, we assemble our second split, \textbf{\benchthirty{}}, to track capability gaps across open-weight and frontier models under multi-attempt evaluation.

\subsection{Benchmark Composition and Metrics}
\label{sec:tasks}
\benchthirty{} consists of \textbf{30 tasks} packaged in Harbor across five mathematical domains (Table~\ref{tab:domains}):
\begin{itemize}
  \item \textbf{Hard (12 tasks):} All 12 refuted conjectures discovered on the 86 Fields-Medalist-associated set.
  \item \textbf{Medium (18 tasks):} Eighteen non-saturated tasks from the 33 refuted conjectures discovered across the 100 randomly sampled set (32 on the first attempt plus one additional conjecture refuted under multi-attempt runs), after excluding 15 saturated Easy tasks that our base model DeepSeek-V4.1-Flash-1017 already solves on all four attempts (4/4).
\end{itemize}

\begin{table}[!htbp]
  \centering
  \caption{Domain taxonomy and difficulty tiers of \benchthirty{}. Hard tasks come from the Fields-Medalist set; Medium tasks come from the randomly sampled set.}
  \label{tab:domains}
  \small
  \begin{tabular}{llrrr}
    \toprule
    Prefix & Mathematical Domain & Med. & Hard & Total \\
    \midrule
    \texttt{ALG} & Algebra \& Rep.\ Theory & 2 & 5 & 7 \\
    \texttt{GEO} & Geometry \& Topology & 3 & 6 & 9 \\
    \texttt{ANA} & Analysis, PDE \& Dynamics & 6 & 1 & 7 \\
    \texttt{PHY} & Math.\ Physics \& Prob. & 5 & 0 & 5 \\
    \texttt{NTL} & Number Theory \& Logic & 2 & 0 & 2 \\
    \midrule
    \textbf{Total} & \textbf{All Five Domains} & \textbf{18} & \textbf{12} & \textbf{30} \\
    \bottomrule
  \end{tabular}
\end{table}

\begin{table*}[!t]
  \centering
  \caption{Main results on \benchthirty{} (30 tasks: Hard~12 and Medium~18). \texttt{Avg@1} is the mean pass rate over 4 independent attempts per task; \texttt{Best@4} is the fraction of tasks solved in at least one of 4 attempts. Overall scores are exact task-weighted averages across all 30 tasks. \sftmodel{} is DeepSeek-V4.1-Flash-1017 after rejection fine-tuning (RFT) on other open conjectures from the mathematical literature (Section~\ref{sec:sft}).}
  \label{tab:main-results}
  \small
  \setlength{\tabcolsep}{5pt}
  \begin{tabular}{@{}lcccccc@{}}
    \toprule
    & \multicolumn{3}{c}{\textbf{Avg@1 (\%)}} & \multicolumn{3}{c}{\textbf{Best@4 (\%)}} \\
    \cmidrule(lr){2-4} \cmidrule(lr){5-7}
    \textbf{Model} & Hard (12) & Medium (18) & Overall (30) & Hard (12) & Medium (18) & Overall (30) \\
    \midrule
    GPT-6.1 Sol & \textbf{87.50} & \textbf{90.28} & \textbf{89.17} & \textbf{100.00} (12/12) & \textbf{94.44} (17/18) & \textbf{96.67} (29/30) \\
    Qwen 4 Max & 37.50 & 58.33 & 50.00 & 50.00 (6/12) & 88.89 (16/18) & 73.33 (22/30) \\
    GLM-5.3 & 45.83 & 62.50 & 55.83 & 66.67 (8/12) & 83.33 (15/18) & 76.67 (23/30) \\
    DeepSeek-V4.1-Flash-1017 & 39.58 & 48.61 & 45.00 & 58.33 (7/12) & 77.78 (14/18) & 70.00 (21/30) \\
    \midrule
    \sftmodel{} (RFT, \S\ref{sec:sft}) & 41.67 & 56.94 & 50.83 & 83.33 (10/12) & 88.89 (16/18) & 86.67 (26/30) \\
    \quad \emph{vs.\ DeepSeek-V4.1-Flash-1017} & \emph{+2.08\,pp} & \emph{+8.33\,pp} & \emph{+5.83\,pp} & \emph{+25.00\,pp} & \emph{+11.11\,pp} & \emph{+16.67\,pp} \\
    \bottomrule
  \end{tabular}
\end{table*}

Extending the single-attempt evaluation of Section~\ref{sec:screening}, each model runs four independent attempts per task (execution and verification details in Appendix~\ref{app:protocol}), and we report single-attempt mean pass rate (\texttt{Avg@1}) alongside four-attempt coverage (\texttt{Best@4}, the fraction of tasks solved in at least one of four attempts).

\begin{figure*}[!t]
  \centering
  \includegraphics[width=0.88\textwidth]{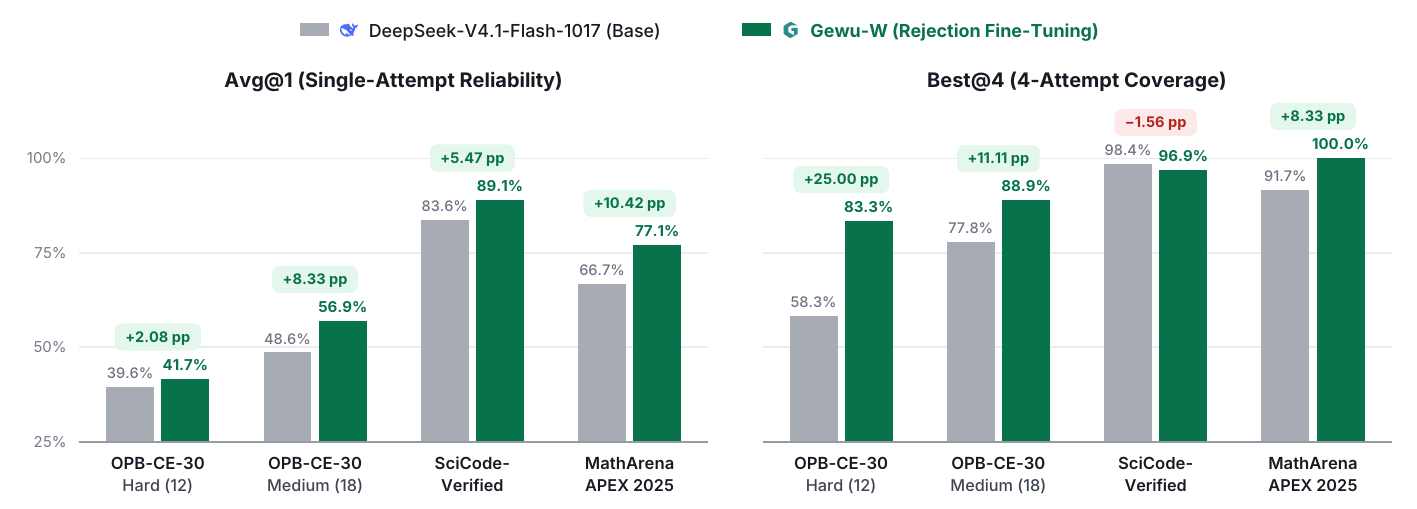}
  \caption{Base (\texttt{DeepSeek-V4.1-Flash-1017}) vs.\ rejection fine-tuning (\sftmodel{}) across \benchthirty{} (Hard~12 and Medium~18) and out-of-domain benchmarks (SciCode-Verified and MathArena APEX 2025). Trained solely on verified counterexample trajectories from other open conjectures in the mathematical literature, \sftmodel{} achieves +25.00\,pp on Hard \texttt{Best@4} and transfers strongly to competition mathematics (+10.42\,pp \texttt{Avg@1}) and scientific coding (+5.47\,pp \texttt{Avg@1}).}
  \label{fig:sft}
\end{figure*}

\subsection{Evaluation Results and Multi-Attempt Headroom}
We evaluate \textbf{GPT-6.1 Sol}, \textbf{Qwen~4 Max}, \textbf{GLM-5.3}, and \textbf{DeepSeek-V4.1-Flash-1017} on \benchthirty{}, alongside our fine-tuned model \textbf{\sftmodel{}} (Section~\ref{sec:sft}); Figure~\ref{fig:overall} and Table~\ref{tab:main-results} summarize the results.

\paragraph{Capability separation across evaluated models.}
\benchthirty{} clearly separates the strongest frontier system from the remaining baselines while also differentiating those models from one another. GPT-6.1 Sol leads at 89.17\% \texttt{Avg@1} and 96.67\% \texttt{Best@4} (29/30, solving all 12 Hard tasks), ahead of all other baselines by 33--44\,pp in \texttt{Avg@1}. Among the remaining models, GLM-5.3 achieves the strongest baseline \texttt{Avg@1} (55.83\%) and Hard coverage (8/12); Qwen~4 Max performs strongly on Medium (\texttt{Best@4} 16/18) but falls sharply on Hard (6/12); and DeepSeek-V4.1-Flash-1017 shows lower Medium reliability yet surpasses Qwen~4 Max on Hard coverage (7/12).

\paragraph{Multi-attempt headroom motivating post-training.}
Across GLM-5.3, Qwen~4 Max, and DeepSeek-V4.1-Flash-1017, every model exhibits a pronounced Medium-to-Hard difficulty drop alongside a \textbf{20.83--25.00\,pp} gap between overall \texttt{Avg@1} and \texttt{Best@4}. Because refuting a research conjecture hinges on selecting a productive invariant or construction early in a long derivation, this large sampling gap shows that open-weight models already possess latent counterexample search capability across multiple rollouts---motivating our rejection fine-tuning study next.

\section{Enhancing Counterexample Discovery via Rejection Fine-Tuning}
\label{sec:sft}
Beyond benchmarking, we also run \textbf{DeepSeek-V4.1-Flash-1017} to search for counterexamples on other open conjectures from the mathematical literature (outside our evaluation benchmarks), recording full problem-solving trajectories spanning literature lookup, conjecture reduction, candidate construction, and Python/SymPy verification. Retaining only trajectories whose counterexamples pass verification, we apply rejection fine-tuning (RFT) to DeepSeek-V4.1-Flash-1017 to obtain \textbf{\sftmodel{}}\footnote{\fontsize{8}{9}\selectfont \sftmodel{} model card: {\hypersetup{urlcolor=black,pdfborder={0 0 0.6},urlbordercolor={0 1 1}}\fontsize{7}{8}\usefont{OT1}{cmtt}{m}{n}\urlstyle{same}\url{https://huggingface.co/ontovira/Gewu-W}}.} (training and evaluation details in Appendix~\ref{app:rft}).

\subsection{In-Domain Gains and Cross-Benchmark Generalization}
We evaluate \sftmodel{} against DeepSeek-V4.1-Flash-1017 using four attempts per task on \benchthirty{}, MathArena APEX 2025 \citep{dekoninck2026matharena}, and SciCode-Verified \citep{hu2026scicodeverified}, and a single attempt per task on LongBench~v2 \citep{bai2024longbenchv2}. As shown in Figure~\ref{fig:sft} (complete numerical table in Table~\ref{tab:sft}, Appendix~\ref{app:rft}), RFT converts the base model's multi-attempt headroom into substantial gains on \benchthirty{}: Hard-tier \texttt{Best@4} rises by \textbf{+25.00\,pp} (58.33\% to 83.33\%, 10/12, surpassing all other non-flagship baselines and narrowing the gap to GPT-6.1 Sol to two tasks), while Medium \texttt{Avg@1} and \texttt{Best@4} improve by +8.33\,pp and +11.11\,pp, lifting overall \texttt{Best@4} from 70.00\% to \textbf{86.67\% (26/30)}.

Crucially, these gains transfer out-of-domain despite zero competition-math or scientific-coding training samples: \sftmodel{} boosts \texttt{Avg@1} by \textbf{+10.42\,pp} on MathArena APEX 2025 (reaching \textbf{100.00\% \texttt{Best@4}}) and by \textbf{+5.47\,pp} on SciCode-Verified (with a minor $-$1.56\,pp \texttt{Best@4} fluctuation near saturation), while million-token long-context comprehension on LongBench~v2 remains stable at 69.53\%. This confirms that counterexample trajectories instill transferable mathematical reduction and programmatic-verification skills rather than narrow formatting heuristics.

\subsection{Adaptive Exploration and Verification Behavior}
Trajectory telemetry on \benchthirty{} reveals how RFT reshapes problem-solving behavior across difficulty regimes:
\begin{itemize}
  \item \textbf{More decisive convergence on Medium tasks:} Average wall-clock time per attempt drops by \textbf{55.7\%}, indicating that \sftmodel{} identifies productive constructions and closes verification loops without redundant detours.
  \item \textbf{Deeper, persistent exploration on Hard tasks:} Rather than abandoning difficult conjectures early, \sftmodel{} increases terminal command invocations by \textbf{+18.2\%} and search and retrieval calls by \textbf{+26.2\%}. It systematically designs numerical and symbolic experiments, such as SymPy checks of algebraic identities, to test candidate constructions and validate refutation steps, directly driving the +25.00\,pp \texttt{Best@4} gain on Hard tasks.
\end{itemize}

\section{Discussion, Limitations, and Conclusion}
\paragraph{Why open-conjecture discovery and counterexample trajectories scale.}
Pairing \benchopen{} with \benchthirty{} separates two distinct evaluation goals that single-tier benchmarks often conflate. Because \benchopen{} evaluates unresolved conjectures directly without pre-filtering for refutability, it resists rapid saturation: as future models surpass current frontier baselines, newly discovered counterexamples on the remaining open conjectures naturally expand the known frontier while preserving backward-compatible comparison. Meanwhile, the cross-domain transfer of \sftmodel{} to MathArena APEX 2025 and SciCode-Verified highlights why counterexample construction is an unusually rich post-training signal: refuting a research conjecture forces a model to alternate between abstract structural reduction and executable hypothesis testing (e.g., symbolic algebra and exhaustive enumeration), directly strengthening skills shared by competition problem solving and scientific computing. At the same time, the minor $-$1.56\,pp dip in SciCode-Verified \texttt{Best@4} alongside its +5.47\,pp \texttt{Avg@1} gain reflects a known trade-off of rejection fine-tuning between single-run decisiveness and multi-sample diversity near ceiling.

\paragraph{Limitations and scope boundaries.}
Several limitations merit explicit note:
\begin{enumerate}
  \item \textbf{Open truth values and domain balance:} Unsolved conjectures in \benchopen{} may be true statements or simply beyond current LLM capability, so discovery rates represent lower bounds on the true fraction of false conjectures. In \benchthirty{}, multi-attempt evaluation across long-horizon reasoning tasks also entails substantial compute, leaving room to expand coverage in \texttt{NTL} and Hard-tier \texttt{PHY} and \texttt{ANA}.
  \item \textbf{Literature access vs.\ historical novelty:} Because solvers may consult public literature to mirror realistic mathematical workflows, acceptance measures end-to-end refutation and verification competence on the stated formulation rather than training-data independence or historical priority, as exemplified by \texttt{ALG-4}.
  \item \textbf{Reference-free judging vs.\ formal certification:} Although frontier reasoning judges exhibit high cross-family consistency (Appendix~\ref{app:protocol}), natural-language proof review remains fallible on intricate geometric or homological arguments and does not equate to Lean~4 kernel certification.
  \item \textbf{Statement fidelity:} Counterexamples depend on exact quantifiers and conventions, such as closed-base closure in \texttt{ANA-7} or integral homology spheres in \texttt{GEO-6}, and should not be overclaimed as resolving stronger variants.
\end{enumerate}

\subsection{Conclusion}
We introduced \bench{} (\benchshort{}), a two-split benchmark and post-training framework for evaluating and advancing LLM counterexample construction on open mathematical conjectures. \benchopen{} demonstrates clear capability stratification across 86 Fields-Medalist-associated and 100 randomly sampled open conjectures (12/86 and 31/100 by GPT-6.1 Sol vs.\ 4--5/86 and 24--25/100 across the other baselines; 32/100 combined), while \benchthirty{} provides a controllable 30-task multi-attempt metric that cleanly separates frontier and open-weight models. Applying rejection fine-tuning on verified trajectories from other open conjectures in the mathematical literature yields \sftmodel{}, delivering +25.00\,pp on Hard \texttt{Best@4} and generalizing out-of-domain to MathArena APEX 2025 and SciCode-Verified.

\clearpage
\section*{Impact Statement}
This work seeks to establish rigorous, reproducible evaluation standards for LLMs tackling frontier mathematical conjectures. Counterexample construction helps researchers test hypotheses, sharpen assumptions, and focus human verification effort on concrete witnesses. Conversely, falsely accepted refutations can mislead downstream mathematical work and waste specialist review time. By pairing explicit verification obligations with transparent scope boundaries (Appendix~\ref{app:protocol}), \benchshort{} promotes accountable evaluation while emphasizing that automated benchmark acceptance does not substitute for formal proof checking or peer-reviewed mathematical certification.

\bibliography{references}
\bibliographystyle{icml2026}
\clearpage
\appendix
\setcounter{dbltopnumber}{2}
\renewcommand{\textfraction}{0.01}
\renewcommand{\bottomfraction}{0.88}
\renewcommand{\dbltopfraction}{0.9}

\section{Evaluation Protocol and Cross-Judge Stability Analysis}
\label{app:protocol}

\subsection{Evaluation Setup and Automated Judging}
\paragraph{Solver setup.}
Each conjecture is evaluated as a self-contained Harbor task where solvers run at maximum reasoning effort with Python execution and web search enabled. We evaluate a single attempt per conjecture on \benchopen{} and four independent attempts per task on \benchthirty{}; runs that time out or return no final submission receive zero credit.

\begin{table*}[!b]
  \centering
  \caption{Complete rejection fine-tuning (RFT) evaluation results comparing DeepSeek-V4.1-Flash-1017 (Base) against \sftmodel{} across \benchthirty{} and external out-of-domain benchmarks. Training conjectures have zero overlap with all evaluation benchmarks.}
  \label{tab:sft}
  \small
  \begin{tabular*}{\textwidth}{@{\extracolsep{\fill}}llcccccc@{}}
    \toprule
    & & \multicolumn{3}{c}{\textbf{Avg@1 (\%)}} & \multicolumn{3}{c}{\textbf{Best@4 (\%)}} \\
    \cmidrule(lr){3-5} \cmidrule(lr){6-8}
    \textbf{Benchmark} & \textbf{Scope} & Base & \sftmodel{} & $\Delta$ & Base & \sftmodel{} & $\Delta$ \\
    \midrule
    \benchthirty{} Hard (12) & In-domain & 39.58 & \textbf{41.67} & +2.08\,pp & 58.33 & \textbf{83.33} & \textbf{+25.00\,pp} \\
    \benchthirty{} Medium (18) & In-domain & 48.61 & \textbf{56.94} & \textbf{+8.33\,pp} & 77.78 & \textbf{88.89} & \textbf{+11.11\,pp} \\
    \benchthirty{} Overall (30) & In-domain & 45.00 & \textbf{50.83} & +5.83\,pp & 70.00 & \textbf{86.67} & \textbf{+16.67\,pp} \\
    \midrule
    MathArena APEX 2025 (12) & Out-of-domain (Math) & 66.67 & \textbf{77.08} & \textbf{+10.42\,pp} & 91.67 & \textbf{100.00} & \textbf{+8.33\,pp} \\
    SciCode-Verified & Out-of-domain (Sci.\ Code) & 83.59 & \textbf{89.06} & \textbf{+5.47\,pp} & \textbf{98.44} & 96.88 & $-$1.56\,pp \\
    LongBench v2 & Out-of-domain (Long Context) & 69.53 & 69.53 & 0.00\,pp & --- & --- & --- \\
    \bottomrule
  \end{tabular*}
\end{table*}

\paragraph{Automated judging.}
Without pre-stored reference answers, an automated reasoning judge evaluates each submission blind against the problem statement (at maximum reasoning effort with web search enabled) and issues a binary verdict (\texttt{is\_counterexample}) on whether the proposed object is explicitly specified, satisfies all hypotheses, and refutes the claimed conclusion.

\subsection{Cross-Judge Consistency and Judge Reliability on \benchthirty{}}
\label{app:judge-stability}
To examine how consistent \texttt{is\_counterexample} verdicts are across evaluator models and validate our primary judge, we evaluate $N=228$ delivered \benchthirty{} submissions from \textbf{GPT-6.1 Sol} ($111$ submissions) and \textbf{GLM-5.3} ($117$ submissions) blind across \textbf{four reasoning judges from three model families}: \textbf{GPT-6.2 Sol}, \textbf{Gemini~4 Neon}, \textbf{GPT-6 Luna}, and \textbf{DeepSeek-V4.1-Flash-1214}.

\begin{figure}[!t]
  \centering
  \includegraphics[width=0.96\columnwidth]{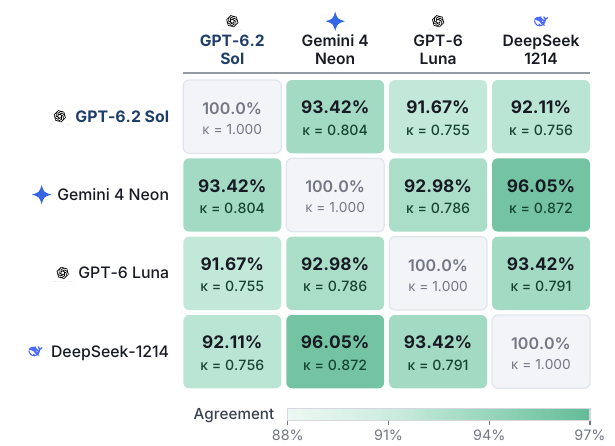}
  \caption{Cross-judge agreement on \texttt{is\_counterexample} across four reasoning judges over $N=228$ delivered \benchthirty{} submissions ($111$ from GPT-6.1 Sol and $117$ from GLM-5.3). Each cell reports pairwise agreement rate (\%) on top and chance-corrected Cohen's $\kappa$ below.}
  \label{fig:judge-consistency}
\end{figure}

As shown in Figure~\ref{fig:judge-consistency}, \texttt{is\_counterexample} judgments exhibit high cross-family similarity: across all six judge pairs, sample-level agreement spans \textbf{91.67\%--96.05\%} ($209/228$ to $219/228$, $\kappa = 0.755\text{--}0.872$), reaching \textbf{98.20\%--99.10\%} on GPT-6.1 Sol with zero task-level \texttt{Best@4} flips across all 30 tasks. In particular, \textbf{GPT-6.2 Sol} achieves \textbf{91.67\%--93.42\%} agreement ($\kappa = 0.755\text{--}0.804$) with every other judge family---reaching $93.42\%$ ($\kappa = 0.804$) with Gemini~4 Neon---confirming that frontier reasoning models such as GPT-6.2 Sol provide reliable automated judging.

\section{RFT and Cross-Benchmark Evaluation}
\label{app:rft}

\subsection{Rejection Fine-Tuning Overview}
To obtain \sftmodel{}, we apply rejection fine-tuning (RFT) to DeepSeek-V4.1-Flash-1017 on verified counterexample trajectories collected from open conjectures in the mathematical literature, strictly disjoint from \benchopen{}, \benchthirty{}, and all downstream evaluation sets.

\subsection{Cross-Benchmark Evaluation Setup}
We evaluate DeepSeek-V4.1-Flash-1017 (Base) and \sftmodel{} at maximum reasoning effort across four benchmarks (Table~\ref{tab:sft}): \benchthirty{} (12 Hard and 18 Medium tasks), MathArena APEX 2025 \citep{dekoninck2026matharena} (12 competition math problems), and SciCode-Verified \citep{hu2026scicodeverified} (scientific coding tasks), each scored over four independent attempts per problem (\texttt{Avg@1} and \texttt{Best@4}), alongside million-token LongBench~v2 \citep{bai2024longbenchv2} scored by single-pass accuracy.

\end{document}